\documentclass[letterpaper]{article} 
\usepackage{aaai2027}  
\nocopyright
\usepackage[hyphens]{url}  
\usepackage{graphicx} 
\usepackage{natbib}  
\usepackage{caption} 
\usepackage{algorithm}
\usepackage{algorithmic}
\usepackage{amsmath}
\usepackage{amssymb}
\usepackage{bm}
\usepackage{subcaption}
\usepackage{placeins}

\usepackage{newfloat}
\usepackage{listings}
\DeclareCaptionStyle{ruled}{labelfont=normalfont,labelsep=colon,strut=off} 
\floatstyle{ruled}
\newfloat{listing}{tb}{lst}{}
\floatname{listing}{Listing}

\usepackage{booktabs}
\usepackage{multirow}

\title{DyFlow: Learning Motion-aware Representations for Vision-Language-Action Flow Policies}

\author{
    Qiyu Sun, Zhewen Zhang, Xun Liu, Tianli Feng, JingXu, Yang Tang\thanks{Qiyu Sun, Zhewen Zhang, Xun Liu, Tianli Feng, JingXu, Yang Tang are with the School of Information Science and Engineering, East
China University of Science and Technology, Shanghai 200237, China (e-mail:
qiyusun@ecust.edu.cn).}\\
}
\affiliations{}

\begin{document}

\maketitle

\begin{abstract}


Vision-Language-Action (VLA) models have recently achieved remarkable success in robotic manipulation. 
However, most existing methods either ignore explicit manipulation dynamics or require adjacent observations to learn motion representations during training, which are unavailable at inference time, resulting in a train--inference mismatch and suboptimal policy learning. To address this issue, we propose \textbf{DyFlow}, a \textbf{Dy}namics-aware \textbf{Flow}  policy that explicitly models manipulation dynamics while preserving train--inference consistency. 
DyFlow first pretrains a semantic--motion disentangled representation learner to extract motion-centric representations from adjacent observations. 
The learned motion knowledge is then distilled into the VLA policy through a set of learnable motion latent queries, enabling motion-aware representation learning from a single observation at inference. 
Finally, we introduce a dual flow-head architecture for robust action prediction. 
Extensive experiments on CALVIN, LIBERO, and SIMPLER demonstrate that DyFlow consistently outperforms state-of-the-art VLA baselines. Furthermore, qualitative analyses show that the learned motion representations effectively capture manipulation dynamics, leading to more reliable robotic manipulation.

\end{abstract}


\section{Introduction}

Vision-Language-Action (VLA) models have recently emerged as a promising paradigm for robot manipulation by unifying visual perception and language understanding for action generation. 
Benefiting from large-scale vision-language pretraining, representative methods such as RT-2~\cite{zitkovich2023rt}, OpenVLA~\cite{kim2024openvla}, Moto~\cite{chen2025moto}, and FLOWER~\cite{reuss2025flower} have demonstrated remarkable performance across diverse robotic manipulation tasks. 
Most existing VLA policies~\cite{reuss2025flower}, predict robot actions solely from single observation. Such methods primarily learn static semantic representations, implicitly assuming that the current image contains sufficient information for action prediction. However, robotic manipulation is inherently dynamic. Accurate actions depend not only on what exists in the scene, but also on how the scene evolves through object motion, contact transitions, and interaction dynamics.





\begin{figure}[t]
    \centering
    \includegraphics[width=1\linewidth]{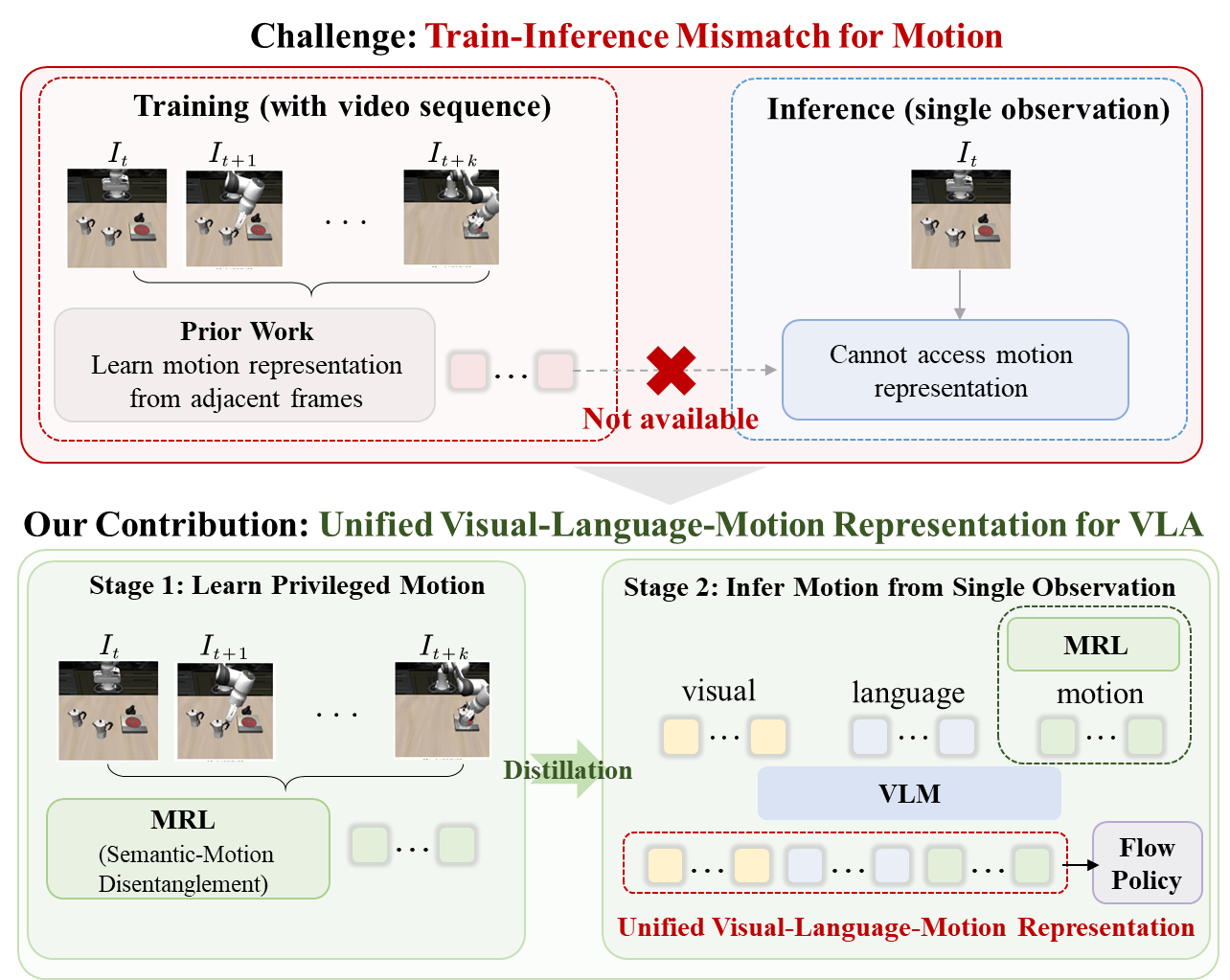}
    \caption{Existing video-based approaches learn motion representations from adjacent observations, leading to a train–inference mismatch because temporal observations are unavailable during deployment. DyFlow resolves this challenge through a two-stage framework that first learns privileged motion-centric representations from videos and then distills them into learnable motion latent queries, allowing the VLM to infer a unified visual-language-motion representation directly from a single observation for motion-aware action generation.
    }
    \label{fig:intro}    
\end{figure}



A natural solution is to leverage temporal observations during training. Moto~\cite{chen2025moto} demonstrates that adjacent observations provide valuable temporal cues for learning latent motion representations through video reconstruction. 
However, these temporal observations are unavailable during deployment, where VLA policies typically operate on only the current observation. 
This discrepancy introduces a train--inference mismatch, causing the learned motion representations to be only partially transferable and ultimately degrading policy performance. 
Moreover, Moto learns scene appearance and manipulation dynamics within a unified latent space, leading to entangled semantic and motion representations. 
Therefore, the key challenge is to exploit temporal supervision during training while enabling explicit motion reasoning from only the current observation at both training and inference.


To address this challenge, as shown in  Figure~\ref{fig:intro}, we propose DyFlow, a Dynamics-aware Flow policy that learns unified visual-language-motion representations through a two-stage framework. 
In the first stage, DyFlow exploits adjacent observations available during training to learn motion-centric representations. Unlike prior methods that entangle scene appearance and motion dynamics in a shared latent space, we explicitly disentangle semantic and motion representations, allowing the Motion Representation Learner (MRL) to focus on manipulation dynamics while suppressing static scene information.
In the second stage, the learned motion knowledge is distilled into the VLA model through a set of learnable motion latent queries. Consequently, the policy learns motion-aware representations using the same single-observation input during both training and inference, effectively eliminating the train--inference mismatch. To further improve action prediction, we introduce a dual flow-head architecture that learns complementary action hypotheses from the shared visual-language-motion representation. 
Extensive experiments on CALVIN, LIBERO, and SIMPLER demonstrate that DyFlow consistently outperforms state-of-the-art (SOTA) VLA methods. Comprehensive ablation studies and qualitative visualizations further verify the effectiveness of the proposed motion representation learning framework and action prediction strategy.

Our contributions are summarized as follows:

\begin{itemize}





\item We introduce a semantic--motion disentangled representation learning framework with dedicated semantic and motion branches, explicitly separating static scene semantics from manipulation dynamics to learn motion-centric representations.

\item A motion latent query framework is proposed to transfer privileged motion knowledge into the VLA, enabling a unified visual-language-motion representation that can be inferred from a single observation at inference time.

\item A dual flow-head architecture learns complementary action hypotheses, improving the robustness of flow-based action generation.

\item Extensive experiments on CALVIN, LIBERO, and SIMPLER demonstrate that DyFlow consistently outperforms SOTA VLA methods. Ablation studies and qualitative visualizations further validate the effectiveness of each proposed component.

\end{itemize}

\section{Related Work}

\subsection{Vision-Language-Action Models}

VLA models formulate robot manipulation as conditional sequence generation by mapping visual observations and language instructions directly to low-level actions. Early works, such as RT-1 \cite{brohan2022rt}, established the paradigm of learning robot policies from large-scale demonstration data, while RT-2 \cite{zitkovich2023rt} further unified internet-scale vision-language pretraining with robotic control. More recent approaches, including OpenVLA \cite{kim2024openvla}, Octo \cite{team2024octo}, and $\pi$0.5 \cite{intelligence2025pi_}, leverage pretrained VLMs together with large cross-embodiment datasets to improve policy generalization.



Despite their success, existing VLA models mainly rely on visual and language tokens for action generation, leaving motion dynamics to be implicitly learned by the policy. In contrast, our method introduces explicit motion tokens alongside visual and language tokens, enabling the VLA model to directly incorporate manipulation dynamics for more effective action generation.


\subsection{Robot Learning from Videos}

Robot learning from videos has emerged as a promising paradigm for acquiring manipulation knowledge from large-scale visual data.
LAPA~\cite{ye2025latent} learns latent action tokens from large-scale videos via frame transitions, enabling action-aware pretraining without explicit robot action annotations.
LatentVLA~\cite{wang2026latentvla} further incorporates latent action representations into VLA models to improve generalization and long-horizon manipulation.
Moto~\cite{chen2025moto} demonstrates that latent motion representations learned from adjacent observations can effectively bridge visual dynamics and robot actions.

Unlike Moto, which relies on adjacent observations for motion representation learning, DyFlow transfers temporally learned motion knowledge into the VLA policy by distillation, maintaining train-inference consistency while preserving explicit motion reasoning.


\subsection{Flow-based Robot Policies}

Diffusion and flow-based generative models have recently become an effective paradigm for robot action generation. Diffusion Policy \cite{chi2025diffusion} first formulates robot control as iterative denoising, achieving strong manipulation performance across diverse tasks. Subsequent methods, including RDT \cite{liu2025rdt}, HybridVLA \cite{liu2025hybridvla}, and $\pi$0 \cite{black2024pi_0}, further improve action generation through Transformer architectures and flow matching. More recently, FLOWER \cite{reuss2025flower} introduces Rectified Flow into VLA policies, significantly reducing inference latency while maintaining competitive performance.



Unlike previous flow-based policies that directly generate actions from visual and language features, DyFlow incorporates explicit motion representations learned from videos into the VLA policy, learning unified visual-language-motion representations that jointly capture semantic intent, visual context, and manipulation dynamics while preserving the efficiency of flow-based action generation.

\begin{figure*}[!t]
    \centering
    \includegraphics[width=1\linewidth]{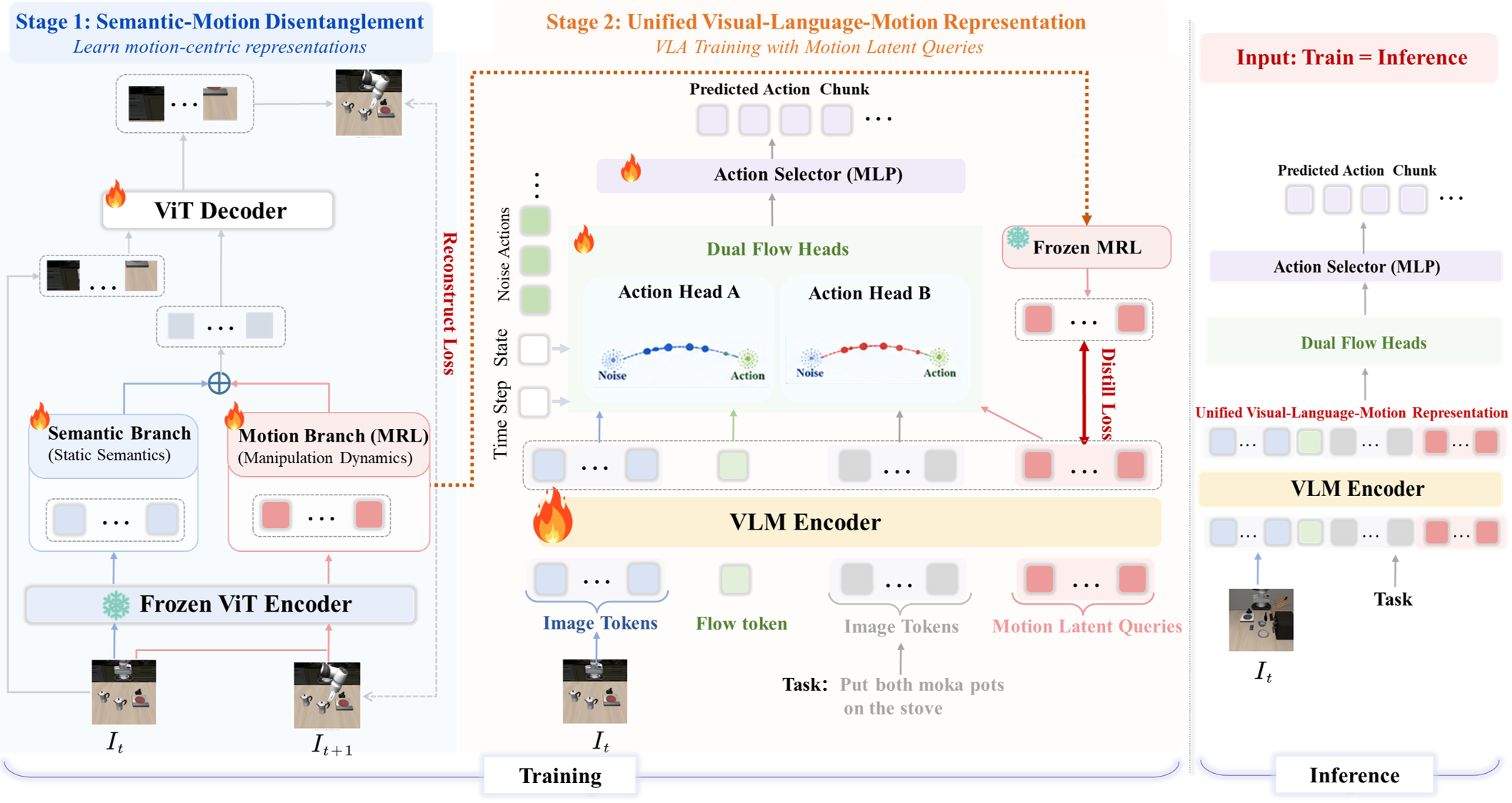}

\caption{
Overview of DyFlow, a dynamics-aware flow policy that learns unified visual-language-motion representations for robotic manipulation.
First, semantic--motion disentangled representation learning extracts motion-centric representations from adjacent observations through self-supervised pretraining.
Second, the learned motion knowledge is transferred into the VLA via motion latent queries, enabling train--inference consistent motion-aware representations from single observations.
Finally, a dual flow-head architecture predicts complementary action hypotheses for robust action generation.
During inference, DyFlow requires only a single observation while preserving the learned motion knowledge.
}
    \label{fig:framework}    
\end{figure*}

\section{Method}

\subsection{Overview}

Existing VLA policies typically generate actions from the current image observation $I_t$ and language instruction $l$, but lack explicit modeling of manipulation dynamics that are crucial for robotic manipulation.  
To address this limitation, we propose DyFlow, a dynamics-aware flow policy that learns motion-centric tokens to construct unified visual-language-motion representations for action generation. As illustrated in Figure~\ref{fig:framework}, DyFlow consists of two stages.
1) Semantic--motion disentangled representation learning.
Adjacent observations are exploited to learn motion-centric representations through reconstruction-based self-supervised pretraining. Specifically, a semantic branch captures static scene information, while a motion branch learns privileged manipulation dynamics, enabling explicit semantic--motion disentanglement.
2) VLA training with motion latent queries.
The motion knowledge learned in Stage~1 is distilled into the VLA through a set of learnable motion latent queries, enabling the VLM to learn unified visual-language-motion representations with the same input paradigm during both training and inference. 
The resulting representations are then fed into dual flow-based action heads to predict complementary action hypotheses, whose outputs are fused by a  action selector to produce the final action.

In the following, we first introduce semantic-motion disentangled representation learning for motion-centric representation learning. We then present the motion-aware VLA training pipeline based on the pretrained MRL. Finally, we describe the proposed dual flow-based action heads for robust action prediction.

\subsection{Semantic-Motion Disentanglement}

As illustrated in Figure~\ref{fig:framework}, the first stage aims to learn privileged motion representations from adjacent frames in a self-supervised manner. 
Unlike previous methods~\cite{chen2025moto} that learn a unified latent representation, we explicitly disentangle static semantics and manipulation dynamics into two complementary latent branches. 
The semantic branch serves as an auxiliary branch that captures scene appearance, encouraging the motion branch to devote its latent capacity to modeling manipulation dynamics rather than static visual content.

The proposed framework follows a standard encoder-decoder architecture. 
Given two consecutive observations $\{I_t, I_{t+1}\}$, both images are first encoded by a frozen pretrained ViT encoder~\cite{he2022masked} to obtain the last-layer patch features $f_t$ and $f_{t+1}$. 
The semantic branch only processes the current observation $f_t$. Specifically, we directly select a compact subset of eight patch tokens from $f_t$, which are projected into a low-dimensional latent space through MLPs. 
In parallel, the motion branch takes the patch features from both observations as input and learns temporal dynamics from their joint representation. The resulting motion features are projected into the same latent space as the semantic branch through another projection network.

Then, the semantic and motion features are independently quantized by two vector-quantization (VQ) codebooks, each with a vocabulary size of 128, producing semantic and motion latent tokens, respectively. Since the motion branch is responsible for learning transferable manipulation dynamics, we collectively refer to the motion projection network as the {Motion Representation Learner (MRL)}.

For reconstruction, the semantic and motion latent tokens are concatenated and projected back into the decoder embedding space through an MLP, forming a compact latent representation shared by the decoder. Conditioned on the current observation $I_t$, a  ViT decoder reconstructs the future observation $I_{t+1}$ from the disentangled latent representation.

The network is optimized using the standard VQ-VAE objective~\cite{van2017neural}, consisting of a reconstruction loss, a vector quantization loss, and a commitment loss. Since semantic and motion representations are quantized independently, the vector quantization loss and commitment loss are computed for both branches and summed during training.

During pretraining, the ViT encoder remains frozen, while both the semantic and motion branches, together with the ViT decoder, are jointly optimized.
By reconstructing the future observation from disentangled semantic and motion representations, the semantic branch explicitly models static scene appearance, allowing the MRL to concentrate on manipulation dynamics. 
After pretraining, the MRL is frozen and provides privileged motion supervision for the subsequent VLA training.


\subsection{Motion-aware VLA Training}

Existing methods~\cite{chen2025moto} extract motion tokens from consecutive observations and directly use them as additional inputs to the VLA during policy learning. However, only the current observation is available during inference, resulting in a train--inference mismatch. To overcome this limitation, we first learn privileged motion representations from consecutive observations using a pretrained MRL. The learned motion knowledge is then distilled into the VLA through a set of learnable motion latent queries, enabling motion-aware policy learning while maintaining train--inference consistency.

Given the current observation and language instruction, the Florence VLM~\cite{xiao2024florence} first extracts image tokens $V$ and text tokens $L$. Following FLOWER~\cite{reuss2025flower}, we prepend a learnable Flow token $F$ for action prediction and further append $N_q$ learnable motion latent queries $Q_m$, forming the input sequence
$
X=[V,F,L,Q_m].
$
All tokens are jointly processed by the Florence encoder,
\begin{equation}
H=\Phi_{\theta_{\rm VLM}}(X),
\end{equation}
whose output is split according to the last $N_q$ tokens,
\begin{equation}
H=[H_p,H_m],
\end{equation}
where $H_p$ denotes the visual-language-policy features, while $H_m$ corresponds to the encoded motion latent queries.

To align the predicted motion features with the privileged motion representations learned in Stage~1, $H_m$ is first projected into the latent space of the pretrained MRL through a  projection head, yielding the predicted motion latent $\hat{H}_m$. The pretrained MRL is frozen throughout Stage~2 and provides the target motion representation ${\mathbf m}$ from consecutive observations. The motion branch is optimized through latent-space distillation,
\begin{equation}
\mathcal{L}_{\rm motion}
=
\mathrm{MSE}(\hat{H}_m,\mathbf m).
\end{equation}

The visual-language-motion representation $H$ is then fed into the proposed action prediction module for future action prediction. 
The overall objective jointly optimizes action prediction and motion distillation, allowing the motion latent queries to be supervised by both objectives. Consequently, the learned motion representations are aligned with the privileged motion latent space while remaining directly optimized for downstream manipulation. The detailed design of the proposed dual flow-based action heads is presented in the next subsection.

\subsection{Dual Flow-based Action Heads}

Although the learned motion-aware representations provide informative dynamics for policy learning, robotic manipulation remains inherently multimodal, where multiple valid action trajectories may correspond to the same observation and language instruction. Consequently, a single flow head often captures only one dominant mode of the conditional action distribution, limiting policy diversity and robustness. To address this issue, we introduce two independent flow-based action heads that share the same motion-aware policy features while learning complementary action hypotheses.

Both action heads are implemented as conditional Rectified Flow models~\cite{esser2024scaling} based on the DiT architecture~\cite{peebles2023scalable}. Each head receives the shared policy features $H$ through cross-attention and independently predicts future action chunks. Although both heads share the same visual-language-motion representation, they maintain independent parameters to capture complementary modes of the conditional action distribution.
Specifically, we instantiate two conditional Rectified Flow models,
\begin{equation}
\mathcal{F}
=
\{v_{\theta_1},v_{\theta_2}\},
\end{equation}
where both heads adopt identical architectures but maintain independent parameters. 
Following Rectified Flow, for each head $e\in\{1,2\}$, a flow time $t^{(e)}\sim\mathcal U(0,1)$ and Gaussian noise $\mathbf z_1^{(e)}\sim\mathcal N(\mathbf0,\mathbf I)$ are independently sampled to construct the noisy trajectory
\begin{equation}
\mathbf z_t^{(e)}
=
(1-t^{(e)})\mathbf a_k
+
t^{(e)}\mathbf z_1^{(e)}.
\end{equation}
The velocity field is then estimated as
\begin{equation}
v_{\theta_e}
\!\left(
\mathbf z_t^{(e)},
t^{(e)},
H
\right),
\end{equation}
where $H$ already encodes visual observations, language instructions, and the distilled motion-aware representations through the shared Florence encoder. 
Each flow head is optimized using the standard Rectified Flow objective,
\begin{equation}
\mathcal L_{\rm flow}^{(e)}
=
\mathbb E
\left[
\left\|
\mathbf z_1^{(e)}
-
\mathbf a_k
-
v_{\theta_e}
(
\mathbf z_t^{(e)},
t^{(e)},
H
)
\right\|_2^2
\right].
\end{equation}
Each flow head is optimized using the standard Rectified Flow objective. The two flow heads independently generate candidate action chunks and  a MLP then serves as an action selector, taking the two candidates as input and selecting the final action prediction.
The two flow heads are jointly optimized under the shared motion-aware policy representation while maintaining independent parameters, encouraging them to model different modes of the conditional action distribution.

\section{Expriments}

\subsection{Exprimental Settings}

\subsubsection{Datasets and compared methods}

We evaluate our method on three benchmarks: CALVIN~\cite{mees2022calvin}, LIBERO~\cite{liu2023libero}, and SIMPLER~\cite{li2024evaluating}. 
CALVIN focuses on long-horizon manipulation, LIBERO evaluates cross-task generalization, and SIMPLER assesses policy robustness under diverse visual variations.


\textbf{CALVIN} consists of 34 primitive manipulation skills (e.g., opening drawers and pressing buttons), where each evaluation task requires the robot to execute a sequence of five consecutive actions. We follow the standard ABC$\rightarrow$D protocol, training on environments A--C and evaluating zero-shot on the unseen environment D.
On CALVIN, we compare our method with 
DP~\cite{chi2025diffusion}, Moto~\cite{chen2025moto}, OpenVLA~\cite{kim2024openvla}, $\pi$0 ~\cite{black2024pi_0}, Robo-Flamingo~\cite{li2024vision}, SuSIE~\cite{black2024zero}, GR-1~\cite{wu2024unleashing}, RoboVLMs~\cite{liu2025towards}, Dita~\cite{hou2025dita}, MoDE~\cite{reuss2025efficient}, Seer-Large~\cite{tian2025predictive}, UniVLA~\cite{wang2025unified}, and FLOWER~\cite{lipman2022flow}.

\textbf{LIBERO} consists of four benchmark suites: Spatial, Object, Goal, and Long, evaluating generalization over spatial relationships, object variations, task goals, and long-horizon task compositions, respectively. Following the standard protocol, models are trained on the official demonstrations and evaluated over 50 episodes per task.
On LIBERO, we compare our method with 
DP~\cite{chi2025diffusion}, Octo~\cite{team2024octo}, OpenVLA \cite{kim2024openvla}, $\pi$0 ~\cite{black2024pi_0}, TraceVLA \cite{zheng2025tracevla}, CoT-VLA \cite{zhao2025cot}, OpenVLA-OFT~\cite{kim2025fine}, $\pi$0-FAST~\cite{pertsch2025fast}, Dita~\cite{hou2025dita}, FLOWER~\cite{reuss2025flower}, $\pi$0.5-ki~\cite{driess2026knowledge}, and ThinkAct \cite{huang2026thinkact}.

\textbf{SIMPLER} evaluates the generalization of robot manipulation policies under diverse distribution shifts. 
We evaluate on the Google Robot benchmark, which includes the language-conditioned tasks \emph{Pick Coke Can}, \emph{Move Near}, and \emph{Open/Close Drawer}. 
On SIMPLER, we compare our method with 
RT-1-X~\cite{brohan2022rt}, RT-2-X~\cite{zitkovich2023rt}, Octo~\cite{team2024octo}, OpenVLA~\cite{kim2024openvla}, and Moto~\cite{chen2025moto}.

\subsubsection{Metric}
Following the official evaluation protocols, we report sequence success rates and average successful sequence length on CALVIN, and task success rates together with the average success rate on LIBERO and SIMPLER.
In all tables, the best and second-best results are highlighted in \textbf{bold} and \underline{underlined}, respectively.

\subsubsection{Training Details}

Training is performed in two stages.

\textbf{Stage 1.}
We first pretrain the MRL in a self-supervised manner using adjacent observations. The visual encoder is initialized with a ViT-L/16 pretrained on ImageNet-1K and remains frozen throughout this stage. An additional learnable patch token is introduced for attention visualization. The MRL and ViT decoder are jointly optimized using the reconstruction objective to learn semantic-motion disentangled representations.

\textbf{Stage 2.}
The VLM and two flow-based action heads are initialized from the released FLOWER-200h checkpoint~\cite{reuss2025flower}. The pretrained MRL is frozen and serves as a privileged teacher for latent-space distillation. 
Specifically, the learnable motion latent queries have a dimension of $B\times8\times1024$, where $B$ denotes the batch size. They are projected into a latent representation of dimension $B\times8\times768$ and supervised to match the motion representations extracted by the frozen MRL.
After the VLM learns the motion representations, we freeze the VLM backbone and further optimize only the two action heads together with the action selector. The policy predicts a chunk of 10 consecutive actions from the current observation.

Unless otherwise specified, all experiments are conducted on 8 NVIDIA RTX 4090 GPUs with a batch size of 8 per GPU. We use the AdamW optimizer with a peak learning rate of $2\times10^{-5}$, $\beta=(0.9,0.95)$, and a weight decay of 0.05. More details are provided in Appendix A.

\subsection{Qualitative Results}

\begin{figure*}[!t]
    \centering
    \includegraphics[width=1\linewidth]{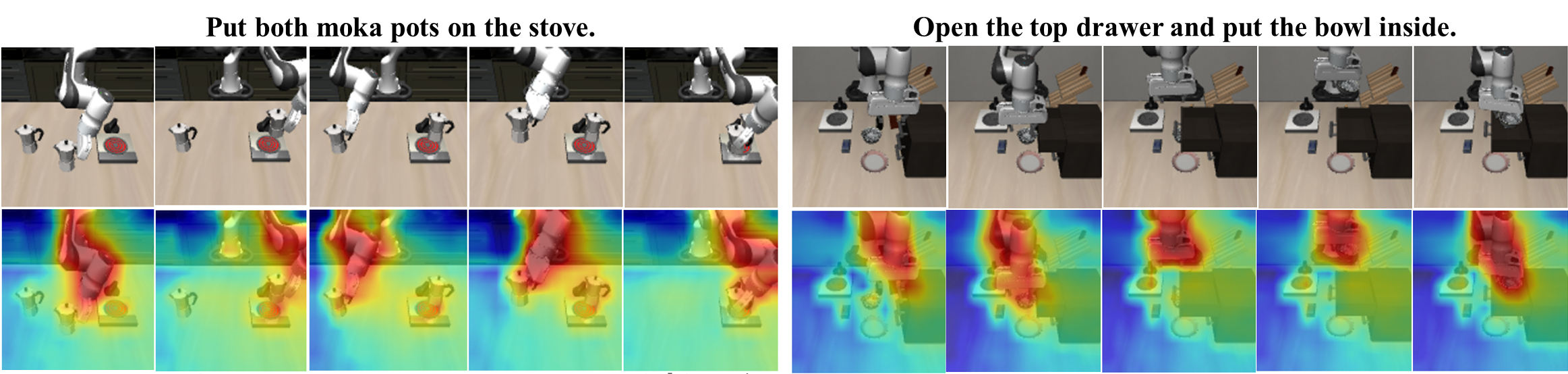}
    \caption{Visualization of task execution and learned motion representations. The top row shows image sequences of two representative LIBERO manipulation tasks successfully completed by DyFlow, while the bottom row presents the corresponding attention maps. The learned representations consistently highlight task-relevant manipulation dynamics.}
    \label{fig:video}    
\end{figure*}

For visualization only, we prepend a standard learnable \texttt{[CLS]} token to the image patch tokens during image reconstruction. Following the standard Vision Transformer, we visualize the attention from the \texttt{[CLS]} token to all image patches in the last Transformer layer. Since the \texttt{[CLS]} token aggregates global information for reconstruction, its attention map reveals the image regions that contribute most to the learned motion representations.

As shown in Figure~\ref{fig:video}, we visualize the execution process of two representative tasks from the LIBERO benchmark.
The attention consistently focuses on the manipulated objects and robot--object interaction regions while suppressing irrelevant background regions. This behavior indicates that the learned motion representations effectively disentangle manipulation dynamics from static scene appearance, enabling the policy to capture task-relevant motion cues for robust manipulation.
Additional visualization results are provided in Appendix B.

\subsection{Quantitative Results}

\subsubsection{Performance on CALVIN}


Table~\ref{tab:calvin} reports the results on CALVIN under the ABC$\rightarrow$D protocol. DyFlow achieves the best performance across all evaluation metrics, obtaining a success length of 4.60. 
Compared with the previous SOTA method FLOWER, DyFlow improves the success rates by 0.5\%, 1.8\%, 2.1\%, 3.0\%, and 3.7\% for completing one to five consecutive tasks, respectively. The progressively larger gains demonstrate that explicit motion modeling becomes increasingly beneficial as the task horizon grows, improving long-horizon policy execution by reducing error accumulation.

\FloatBarrier

\begin{table}[!t]
\centering
\renewcommand{\arraystretch}{1.25}
\resizebox{\linewidth}{!}{
\begin{tabular}{lcccccc}
\toprule
\multirow{2}{*}{Method} &
\multicolumn{5}{c}{Tasks Completed in a Row (\%)$\uparrow$} &
\multirow{2}{*}{Succ. Len$\uparrow$} \\
\cmidrule(lr){2-6}
&  1 & 2 & 3 & 4 & 5 & \\
\midrule
DP& 63.5& 35.3& 19.4& 10.7& 6.4& 1.35 \\
Moto & 89.7 & 72.9 & 60.1 & 48.4 & 38.6 & 3.10 \\
OpenVLA& 91.3& 77.8& 62.0& 52.1& 43.5& 3.27\\
$\pi$0&94.3 &87.0 &{77.9} &68.5 &59.4& 3.87 \\
Robo-Flamingo & 82.4& 61.9& 46.6& 33.1 &23.5& 2.47 \\
SuSIE & 87.0 &69.0 & 49.0& 38.0 &26.0 & 2.69 \\
GR-1 & 85.4 &71.2 &59.6 &49.7 &40.1 & 3.06 \\
RoboVLMs& 98.0 &93.6 &85.4 &77.8 &70.4 & 4.25 \\
Dita &94.5& 82.5& 72.8& 61.3& 50.0& 3.61 \\
MoDE& 96.2& 88.9& 81.1& 71.8& 63.5& 4.01 \\
Seer-Large& 96.3& 91.6& 86.1& 80.3& 74.0& 4.28 \\
UniVLA& 98.9 &94.8 &89.0 &82.8 &75.1 &4.41 \\
FLOWER& \underline{99.4} & \underline{95.8} & \underline{90.7} & \underline{84.9} & \underline{77.8} & \underline{4.53} \\

\textbf{Ours (DyFlow)}          & \textbf{99.9} & \textbf{97.6} & \textbf{92.8} &
\textbf{87.9} & \textbf{81.5} & \textbf{4.60} \\
\bottomrule
\end{tabular}
}
\caption{Performance on the CALVIN benchmark (ABC$\rightarrow$D).}
\label{tab:calvin}
\end{table}

\begin{table}[t]
\centering
\renewcommand{\arraystretch}{1.25}
\resizebox{\linewidth}{!}{
\begin{tabular}{lccccc}
\toprule
\textbf{Method}&   \textbf{Spatial} & \textbf{Object} & \textbf{Goal} & \textbf{Long} & \textbf{Avg.} \\
\midrule
DP&  78.3 & 92.5& 68.3& 50.5 &  72.4  \\
Octo &  78.9 & 85.7 & 84.6 & 51.1 & 75.1 \\
OpenVLA  & 84.9 & 88.4 & 79.2 & 53.7 & 76.5 \\
$\pi$0 & 96.8& 98.8& 95.8& 85.2& 94.2 \\
TraceVLA&  84.9 & 85.2 & 75.1 & 54.1 & 74.8 \\
CoT-VLA   & 87.5 & 91.6 & 87.6 & 69.0 & 83.9 \\
OpenVLA-OFT & 97.6 & 98.4 & \underline{97.9}& 94.5& \underline{97.1} \\
$\pi$0-FAST &96.4& 96.8& 88.6& 60.2& 85.5\\
Dita& 84.2& 96.3& 85.4& 63.8& 82.4\\
FLOWER  &97.5 & \underline{99.1} & 96.1 & \underline{94.9} & 96.9 \\
$\pi$0.5-ki \footnotesize{from scratch}  & 96.6& 97.2& 94.6& 84.8&  93.3\\
$\pi$0.5-ki \footnotesize{from generalist model} &\underline{98.0}& 97.8& 95.6& 85.8&94.3\\
ThinkAct &  88.3 & 91.4 & 87.1 & 70.9 & 84.4 \\
\textbf{Ours  (DyFlow)}   & \textbf{98.4} & \textbf{99.4} & \textbf{98.6} &\textbf{95.4}&\textbf{98.0}\\
\bottomrule
\end{tabular}
}
\caption{Performance on LIBERO benchmark.}
\label{tab:reference_vla}
\end{table}

\begin{table*}[!t]
\centering
\resizebox{0.7\textwidth}{!}{
\begin{tabular}{lcccccccccc}
\toprule
\multirow{2}{*}{Method}
& \multicolumn{4}{c}{Pick Coke Can}
& \multicolumn{1}{c}{Move Near}
& \multicolumn{3}{c}{Open / Close Drawer}
& \multicolumn{1}{c}{Overall} \\
\cmidrule(lr){2-5}
\cmidrule(lr){6-6}
\cmidrule(lr){7-9}
\cmidrule(lr){10-10}
& Horizontal & Vertical & Standing & Average
& Average
& Open & Close & Average
& Average \\
\midrule
RT-1-X & \underline{82.0} & 33.0 & 55.0 & 56.7 & 31.7 & \textbf{29.6} & \textbf{89.1} & \textbf{59.7} & 53.4 \\
RT-2-X & 74.0 & \underline{74.0} & 88.0 & \underline{78.7} & \textbf{77.9} & 15.7 & 34.3 & 25.0 & \underline{60.7} \\
Octo & 21.0 & 21.0 & 9.0 & 17.0 & 4.2 & 0.9 & 44.4 & 22.7 & 16.9 \\
OpenVLA & 27.0 & 3.0 & 19.0 & 16.3 & 46.2 & \underline{19.4} & 51.8 & 35.6 & 24.8 \\
Moto & \underline{82.0} & {50.0} & \underline{90.0} & {74.0} & {60.4} & 13.0 & \underline{73.2} & \underline{43.1} & {61.4} \\
\midrule
Ours  (DyFlow) & \textbf{99.0}  & \textbf{93.0}  & \textbf{95.0}  & \textbf{95.7} & \underline{68.3} & 0.0 & 44.4 & 22.2 & \textbf{66.6} \\
\bottomrule
\end{tabular}
}
\caption{Performance on the SIMPLER benchmark. }
\label{tab:simpler}
\end{table*}

\subsubsection{Performance on LIBERO}


Table~\ref{tab:reference_vla} reports the results on LIBERO, which evaluates policy generalization across the Spatial, Object, Goal, and Long task categories. 
DyFlow achieves the best overall success rate of 98.0\%, outperforming the previous best method, OpenVLA-OFT, by 0.9\% and FLOWER by 1.1\%. Moreover, DyFlow consistently establishes new SOTA results across all four task categories, demonstrating its strong generalization capability.

\subsubsection{Performance on SIMPLER}

Table~\ref{tab:simpler} reports the results on the SIMPLER benchmark. 
DyFlow achieves the best overall success rate of 66.6\%. In particular, it significantly improves the \emph{Pick Coke Can} and \emph{Move Near} tasks, reaching success rates of 95.7\% and 68.3\%, respectively. 
These results demonstrate that the learned motion representations generalize well under diverse visual distribution shifts. 
Although DyFlow is less competitive on the contact-rich \emph{Open/Close Drawer} task, such operations rely heavily on precise contact-state estimation and constrained object interactions, which are less effectively captured by visual motion representations. Nevertheless, DyFlow achieves the best overall performance, demonstrating the effectiveness and generalization of the proposed motion-aware representation.


\subsubsection{Ablation Study}

\begin{figure}[!t]
    \centering

    \begin{subfigure}{\linewidth}
        \centering
        \includegraphics[
            width=0.95\linewidth,
            trim=0 0 0 0,
            clip
        ]{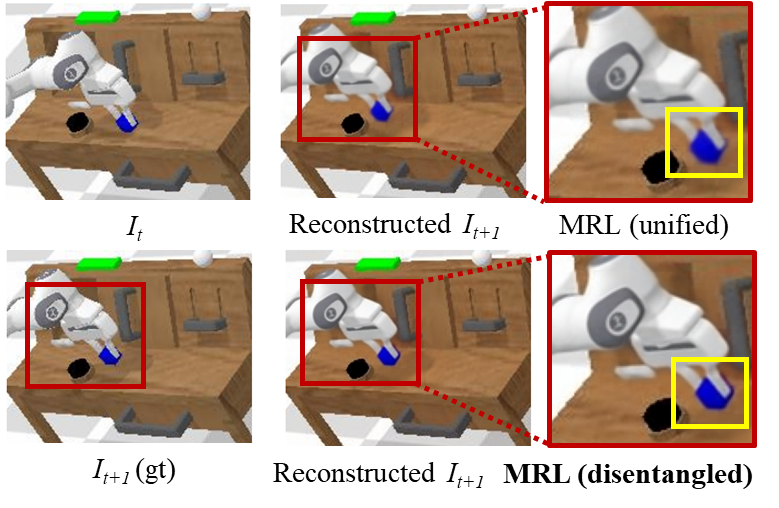}
        \caption{Reconstruction comparison.}
        \label{fig:ablation-recon}
    \end{subfigure}

    \vspace{0.5em}

    \begin{subfigure}{\linewidth}
        \centering
        \includegraphics[
            width=0.95\linewidth,
            trim=0 0 0 0,
            clip
        ]{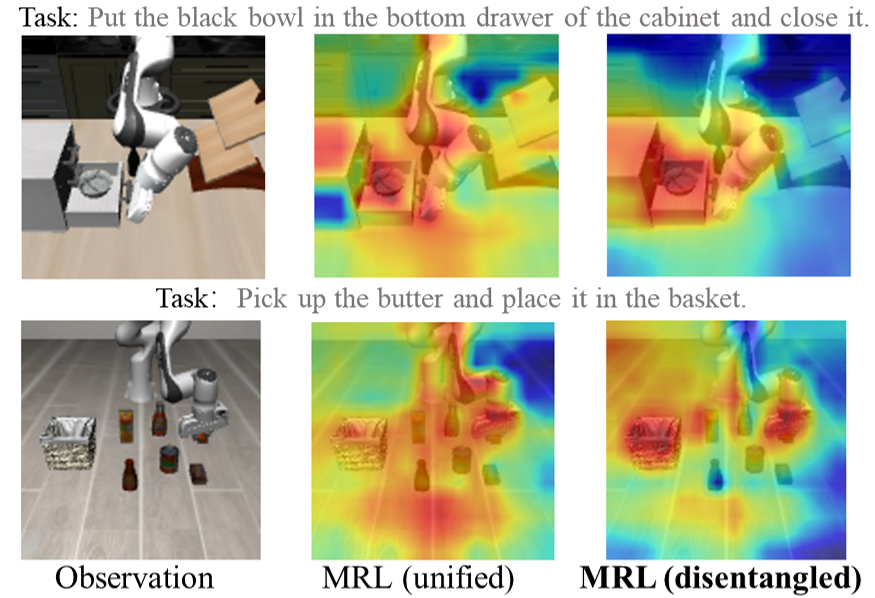}
        \caption{Attention map comparison.}
        \label{fig:ablation-atten}
    \end{subfigure}
    \caption{Visualization of the effectiveness of semantic-motion disentanglement for motion representation learning.  Comparison of (a) future observation reconstruction and (b) attention maps.}
    \label{fig:ablation}
\end{figure}

\begin{table*}[!t]
\centering
\setlength{\tabcolsep}{5pt}
\renewcommand{\arraystretch}{1.15}
\resizebox{0.8\textwidth}{!}{
\begin{tabular}{c|cccccc|ccccc}
\toprule
\multirow{2}{*}{Modules} &
\multicolumn{6}{c|}{CALVIN} &
\multicolumn{5}{c}{LIBERO} \\
\cmidrule(lr){2-7}
\cmidrule(lr){8-12}

&
1 & 2 & 3 & 4 & 5 & Succ. Len &
Spatial & Object & Goal & Long & Avg. \\
\midrule

  Baseline   &  {99.4} & {95.8} & {90.7} &{84.9} & {77.8} & {4.53} &
  97.5 & {99.1} & 96.1 & {94.9} & 96.9
  \\
  Baseline + MRL (Unified) &  99.6&96.6&\underline{91.8}&85.9&78.8&4.53&
      97.4& 99.2 & 96.6 &94.0 & 96.8 \\
  Baseline + MRL (Disentangled) & \underline{99.8}&\underline{97.2}&\underline{91.8}&\underline{86.3}&\underline{79.1}&\underline{4.54}& \underline{98.0}
 & \textbf{99.6}  & \underline{97.4} & \underline{95.1} & \underline{97.5}  \\
  Baseline + MRL (Disentangled) + Dual-head &  \textbf{99.9} & \textbf{97.6} & \textbf{92.8} &
\textbf{87.9} & \textbf{81.5} & \textbf{4.60} &   
\textbf{98.4} & \underline{99.4} & \textbf{98.6} &\textbf{95.4}&\textbf{98.0} \\

\bottomrule
\end{tabular}
}
\caption{Ablation study of DyFlow on CALVIN and LIBERO.}
\label{tab:ablation}
\end{table*}


To evaluate each proposed component, we conduct ablation studies on CALVIN and LIBERO, as summarized in Table~\ref{tab:ablation}. 
Starting from the FLOWER baseline, we progressively introduce three variants: \emph{Baseline + MRL (Unified)}, \emph{Baseline + MRL (Disentangled)}, and \emph{Baseline + MRL (Disentangled) + Dual-head}. 
The unified variant removes the semantic branch and learns a latent representation that jointly encodes scene appearance and manipulation dynamics, while the disentangled variant explicitly separates semantic and motion representations.

Compared with the baseline, the unified MRL brings moderate improvements on CALVIN but fails to consistently improve LIBERO, indicating that simply introducing latent representations is insufficient when semantic and motion information remain entangled. 
Replacing it with the proposed disentangled MRL consistently improves both benchmarks, demonstrating that explicit semantic-motion disentanglement enables the learned motion representations to focus on task-relevant dynamics, providing the motion cues required for effective VLA policy learning.
Furthermore, the proposed dual-head action prediction achieves the best performance on both benchmarks, verifying that multiple specialized action heads further improve policy generalization.

To qualitatively evaluate the learned motion representations, we further compare the \emph{Baseline + MRL (Unified)} and \emph{Baseline + MRL (Disentangled)} variants through future observation reconstruction and attention visualization, corresponding to the ablation study in Table~\ref{tab:ablation}. 
As shown in Figure~\ref{fig:ablation-recon}, both variants reconstruct the static scene faithfully, whereas MRL (Unified) produces noticeably blurrier results in dynamic regions, such as the manipulated object and the robot gripper.
In contrast, the proposed MRL (Disentangled) preserves these manipulation details more accurately, indicating higher-quality motion representations. Furthermore, the attention maps in Figure~\ref{fig:ablation-atten} show that MRL (Disentangled) consistently focuses on manipulated objects and robot--object interaction regions, whereas MRL (Unified) attends to broader background regions such as the tabletop. These results demonstrate that semantic-motion disentanglement effectively suppresses static scene distractions, enabling the learned motion representations to capture task-relevant manipulation dynamics for downstream VLA policy learning.



\section{Conclusion}

This paper presented DyFlow, a dynamics-aware VLA framework that bridges temporal motion supervision and efficient VLA policy learning. DyFlow combines semantic--motion disentangled representation learning, motion latent query-based knowledge transfer, and dual flow-based action heads to learn unified visual-language-motion representations for robust robotic manipulation. Extensive experiments on CALVIN, LIBERO, and SIMPLER demonstrate consistent improvements over strong VLA baselines, validating the effectiveness of the proposed framework. We believe that integrating privileged motion representations into VLA policies provides a promising direction toward more robust and generalizable robotic manipulation.

\newpage
\bibliography{aaai2027}

@article{mees2022calvin,
  title={Calvin: A benchmark for language-conditioned policy learning for long-horizon robot manipulation tasks},
  author={Mees, Oier and Hermann, Lukas and Rosete-Beas, Erick and Burgard, Wolfram},
  journal={IEEE Robotics and Automation Letters},
  volume={7},
  number={3},
  pages={7327--7334},
  year={2022},
  publisher={IEEE}
}

@article{liu2023libero,
  title={Libero: Benchmarking knowledge transfer for lifelong robot learning},
  author={Liu, Bo and Zhu, Yifeng and Gao, Chongkai and Feng, Yihao and Liu, Qiang and Zhu, Yuke and Stone, Peter},
  journal={Advances in Neural Information Processing Systems},
  volume={36},
  pages={44776--44791},
  year={2023}
}

@article{reuss2025flower,
  title={Flower: Democratizing generalist robot policies with efficient vision-language-action flow policies},
  author={Reuss, Moritz and Zhou, Hongyi and R{\"u}hle, Marcel and Ya{\u{g}}murlu, {\"O}mer Erdin{\c{c}} and Otto, Fabian and Lioutikov, Rudolf},
  journal={arXiv preprint arXiv:2509.04996},
  year={2025}
}

@article{chi2025diffusion,
  title={Diffusion policy: Visuomotor policy learning via action diffusion},
  author={Chi, Cheng and Xu, Zhenjia and Feng, Siyuan and Cousineau, Eric and Du, Yilun and Burchfiel, Benjamin and Tedrake, Russ and Song, Shuran},
  journal={The International Journal of Robotics Research},
  volume={44},
  number={10-11},
  pages={1684--1704},
  year={2025},
  publisher={Sage Publications Sage UK: London, England}
}

@article{team2024octo,
  title={Octo: An open-source generalist robot policy},
  author={Team, Octo Model and Ghosh, Dibya and Walke, Homer and Pertsch, Karl and Black, Kevin and Mees, Oier and Dasari, Sudeep and Hejna, Joey and Kreiman, Tobias and Xu, Charles and others},
  journal={arXiv preprint arXiv:2405.12213},
  year={2024}
}

@article{kim2024openvla,
  title={Openvla: An open-source vision-language-action model},
  author={Kim, Moo Jin and Pertsch, Karl and Karamcheti, Siddharth and Xiao, Ted and Balakrishna, Ashwin and Nair, Suraj and Rafailov, Rafael and Foster, Ethan and Lam, Grace and Sanketi, Pannag and others},
  journal={arXiv preprint arXiv:2406.09246},
  year={2024}
}

@inproceedings{zhao2025cot,
  title={Cot-vla: Visual chain-of-thought reasoning for vision-language-action models},
  author={Zhao, Qingqing and Lu, Yao and Kim, Moo Jin and Fu, Zipeng and Zhang, Zhuoyang and Wu, Yecheng and Li, Zhaoshuo and Ma, Qianli and Han, Song and Finn, Chelsea and others},
  booktitle={Proceedings of the Computer Vision and Pattern Recognition Conference},
  pages={1702--1713},
  year={2025}
}

@inproceedings{hou2025dita,
  title={Dita: Scaling diffusion transformer for generalist vision-language-action policy},
  author={Hou, Zhi and Zhang, Tianyi and Xiong, Yuwen and Duan, Haonan and Pu, Hengjun and Tong, Ronglei and Zhao, Chengyang and Zhu, Xizhou and Qiao, Yu and Dai, Jifeng and others},
  booktitle={Proceedings of the IEEE/CVF International Conference on Computer Vision},
  pages={7686--7697},
  year={2025}
}

@inproceedings{zitkovich2023rt,
  title={Rt-2: Vision-language-action models transfer web knowledge to robotic control},
  author={Zitkovich, Brianna and Yu, Tianhe and Xu, Sichun and Xu, Peng and Xiao, Ted and Xia, Fei and Wu, Jialin and Wohlhart, Paul and Welker, Stefan and Wahid, Ayzaan and others},
  booktitle={Conference on Robot Learning},
  pages={2165--2183},
  year={2023},
  organization={PMLR}
}

@inproceedings{chen2025moto,
  title={Moto: Latent motion token as the bridging language for robot manipulation},
  author={Chen, Yi and Ge, Yuying and Li, Yizhuo and Ge, Yixiao and Ding, Mingyu and Shan, Ying and Liu, Xihui},
  booktitle={Proceedings of the IEEE/CVF international conference on computer vision},
  year={2025}
}

@article{brohan2022rt,
  title={Rt-1: Robotics transformer for real-world control at scale},
  author={Brohan, Anthony and Brown, Noah and Carbajal, Justice and Chebotar, Yevgen and Dabis, Joseph and Finn, Chelsea and Gopalakrishnan, Keerthana and Hausman, Karol and Herzog, Alex and Hsu, Jasmine and others},
  journal={arXiv preprint arXiv:2212.06817},
  year={2022}
}

@article{intelligence2025pi_,
  title={$pi\_$0.5: a Vision-Language-Action Model with Open-World Generalization},
  author={Intelligence, Physical and Black, Kevin and Brown, Noah and Darpinian, James and Dhabalia, Karan and Driess, Danny and Esmail, Adnan and Equi, Michael and Finn, Chelsea and Fusai, Niccolo and others},
  journal={arXiv preprint arXiv:2504.16054},
  year={2025}
}

@article{black2024pi_0,
  title={$pi\_0$: A Vision-Language-Action Flow Model for General Robot Control},
  author={Black, Kevin and Brown, Noah and Driess, Danny and Esmail, Adnan and Equi, Michael and Finn, Chelsea and Fusai, Niccolo and Groom, Lachy and Hausman, Karol and Ichter, Brian and others},
  journal={arXiv preprint arXiv:2410.24164},
  year={2024}
}

@inproceedings{ye2025latent,
  title={Latent action pretraining from videos},
  author={Ye, Seonghyeon and Jang, Joel and Jeon, Byeongguk and Joo, Se June and Yang, Jianwei and Peng, Baolin and Mandlekar, Ajay and Tan, Reuben and Chao, Yu-Wei and Lin, Bill Yuchen and others},
  booktitle={International Conference on Learning Representations},
  volume={2025},
  pages={28213--28239},
  year={2025}
}

@inproceedings{wang2026latentvla,
  title={Latentvla: Taming latent space for generalizable and long-horizon bimanual manipulation},
  author={Wang, Junming},
  booktitle={Proceedings of the AAAI Conference on Artificial Intelligence},
  volume={40},
  number={22},
  pages={18593--18601},
  year={2026}
}

@inproceedings{liu2025rdt,
  title={Rdt-1b: a diffusion foundation model for bimanual manipulation},
  author={Liu, Songming and Wu, Lingxuan and Li, Bangguo and Tan, Hengkai and Chen, Huayu and Wang, Zhengyi and Xu, Ke and Su, Hang and Zhu, Jun},
  booktitle={International Conference on Learning Representations},
  volume={2025},
  pages={29982--30009},
  year={2025}
}

@article{liu2025hybridvla,
  title={Hybridvla: Collaborative diffusion and autoregression in a unified vision-language-action model},
  author={Liu, Jiaming and Chen, Hao and An, Pengju and Liu, Zhuoyang and Zhang, Renrui and Gu, Chenyang and Li, Xiaoqi and Guo, Ziyu and Chen, Sixiang and Liu, Mengzhen and others},
  journal={arXiv preprint arXiv:2503.10631},
  year={2025}
}

@article{lipman2022flow,
  title={Flow matching for generative modeling},
  author={Lipman, Yaron and Chen, Ricky TQ and Ben-Hamu, Heli and Nickel, Maximilian and Le, Matt},
  journal={arXiv preprint arXiv:2210.02747},
  year={2022}
}

@article{li2024evaluating,
  title={Evaluating real-world robot manipulation policies in simulation},
  author={Li, Xuanlin and Hsu, Kyle and Gu, Jiayuan and Pertsch, Karl and Mees, Oier and Walke, Homer Rich and Fu, Chuyuan and Lunawat, Ishikaa and Sieh, Isabel and Kirmani, Sean and others},
  journal={arXiv preprint arXiv:2405.05941},
  year={2024}
}

@inproceedings{tian2025predictive,
  title={Predictive inverse dynamics models are scalable learners for robotic manipulation},
  author={Tian, Yang and Yang, Sizhe and Zeng, Jia and Wang, Ping and Lin, Dahua and Dong, Hao and Pang, Jiangmiao},
  booktitle={International Conference on Learning Representations},
  volume={2025},
  pages={92033--92052},
  year={2025}
}

@inproceedings{reuss2025efficient,
  title={Efficient diffusion transformer policies with mixture of expert denoisers for multitask learning},
  author={Reuss, Moritz and Pari, Jyothish and Agrawal, Pulkit and Lioutikov, Rudolf},
  booktitle={International Conference on Learning Representations},
  volume={2025},
  pages={17247--17275},
  year={2025}
}

@article{kim2025fine,
  title={Fine-tuning vision-language-action models: Optimizing speed and success},
  author={Kim, Moo Jin and Finn, Chelsea and Liang, Percy},
  journal={arXiv preprint arXiv:2502.19645},
  year={2025}
}

@article{pertsch2025fast,
  title={Fast: Efficient action tokenization for vision-language-action models},
  author={Pertsch, Karl and Stachowicz, Kyle and Ichter, Brian and Driess, Danny and Nair, Suraj and Vuong, Quan and Mees, Oier and Finn, Chelsea and Levine, Sergey},
  journal={arXiv preprint arXiv:2501.09747},
  year={2025}
}

@article{driess2026knowledge,
  title={Knowledge insulating vision-language-action models: Train fast, run fast, generalize better},
  author={Driess, Danny and Springenberg, Jost and Ichter, Brian and Yu, Lili and Li-Bell, Adrian and Pertsch, Karl and Ren, Allen and Walke, Homer and Vuong, Quan and Shi, Lucy Xiaoyang and others},
  journal={Advances in Neural Information Processing Systems},
  volume={38},
  pages={102867--102888},
  year={2026}
}

@inproceedings{zheng2025tracevla,
  title={Tracevla: Visual trace prompting enhances spatial-temporal awareness for generalist robotic policies},
  author={Zheng, Ruijie and Liang, Yongyuan and Huang, Shuaiyi and Gao, Jianfeng and Daum{\'e} III, Hal and Kolobov, Andrey and Huang, Furong and Yang, Jianwei},
  booktitle={International Conference on Learning Representations},
  volume={2025},
  pages={54277--54296},
  year={2025}
}

@article{huang2026thinkact,
  title={Thinkact: Vision-language-action reasoning via reinforced visual latent planning},
  author={Huang, Chi-Pin and Wu, Yueh-Hua and Chen, Min-Hung and Wang, Frank and Yang, Fu-En},
  journal={Advances in Neural Information Processing Systems},
  volume={38},
  pages={82782--82802},
  year={2026}
}

@article{wang2025unified,
  title={Unified vision-language-action model},
  author={Wang, Yuqi and Li, Xinghang and Wang, Wenxuan and Zhang, Junbo and Li, Yingyan and Chen, Yuntao and Wang, Xinlong and Zhang, Zhaoxiang},
  journal={arXiv preprint arXiv:2506.19850},
  year={2025}
}

@article{liu2025towards,
  title={Towards generalist robot policies: What matters in building vision-language-action models},
  author={Liu, Huaping and Li, Xinghang and Li, Peiyan and Liu, Minghuan and Wang, Dong and Liu, Jirong and Kang, Bingyi and Ma, Xiao and Kong, Tao and Zhang, Hanbo},
  year={2025}
}

@inproceedings{wu2024unleashing,
  title={Unleashing large-scale video generative pre-training for visual robot manipulation},
  author={Wu, Hongtao and Jing, Ya and Cheang, Chilam and Chen, Guangzeng and Xu, Jiafeng and Li, Xinghang and Liu, Minghuan and Li, Hang and Kong, Tao},
  booktitle={International Conference on Learning Representations},
  volume={2024},
  pages={10641--10662},
  year={2024}
}

@inproceedings{black2024zero,
  title={Zero-shot robotic manipulation with pre-trained image-editing diffusion models},
  author={Black, Kevin and Nakamoto, Mitsuhiko and Atreya, Pranav and Walke, Homer and Finn, Chelsea and Kumar, Aviral and Levine, Sergey},
  booktitle={International Conference on Learning Representations},
  volume={2024},
  pages={33431--33452},
  year={2024}
}

@inproceedings{li2024vision,
  title={Vision-language foundation models as effective robot imitators},
  author={Li, Xinghang and Liu, Minghuan and Zhang, Hanbo and Yu, Cunjun and Xu, Jie and Wu, Hongtao and Cheang, Chilam and Jing, Ya and Zhang, Weinan and Liu, Huaping and others},
  booktitle={International Conference on Learning Representations},
  volume={2024},
  pages={26703--26721},
  year={2024}
}

@inproceedings{esser2024scaling,
  title={Scaling rectified flow transformers for high-resolution image synthesis},
  author={Esser, Patrick and Kulal, Sumith and Blattmann, Andreas and Entezari, Rahim and M{\"u}ller, Jonas and Saini, Harry and Levi, Yam and Lorenz, Dominik and Sauer, Axel and Boesel, Frederic and others},
  booktitle={Forty-first international conference on machine learning},
  year={2024}
}

@article{van2017neural,
  title={Neural discrete representation learning},
  author={Van Den Oord, Aaron and Vinyals, Oriol and others},
  journal={Advances in neural information processing systems},
  volume={30},
  year={2017}
}

@inproceedings{he2022masked,
  title={Masked autoencoders are scalable vision learners},
  author={He, Kaiming and Chen, Xinlei and Xie, Saining and Li, Yanghao and Doll{\'a}r, Piotr and Girshick, Ross},
  booktitle={Proceedings of the IEEE/CVF conference on computer vision and pattern recognition},
  pages={16000--16009},
  year={2022}
}

@inproceedings{xiao2024florence,
  title={Florence-2: Advancing a unified representation for a variety of vision tasks},
  author={Xiao, Bin and Wu, Haiping and Xu, Weijian and Dai, Xiyang and Hu, Houdong and Lu, Yumao and Zeng, Michael and Liu, Ce and Yuan, Lu},
  booktitle={Proceedings of the IEEE/CVF Conference on Computer Vision and Pattern Recognition},
  pages={4818--4829},
  year={2024}
}

@inproceedings{peebles2023scalable,
  title={Scalable diffusion models with transformers},
  author={Peebles, William and Xie, Saining},
  booktitle={Proceedings of the IEEE/CVF international conference on computer vision},
  pages={4195--4205},
  year={2023}
}


\end{document}